\documentclass{article}
\PassOptionsToPackage{numbers}{natbib}
\usepackage[main,final]{neurips_2026}

\usepackage[utf8]{inputenc}
\usepackage[T1]{fontenc}
\usepackage[pagebackref, breaklinks=true, colorlinks,citecolor=citecolor, linkcolor=linkcolor, bookmarks=false]{hyperref}
\usepackage{url}
\usepackage{booktabs}
\usepackage{capt-of}
\usepackage{amsfonts}
\usepackage{nicefrac}
\usepackage{microtype}
\usepackage[table,dvipsnames]{xcolor}
\usepackage{xspace}
\usepackage{amsmath, amssymb}
\usepackage{amsthm}

\theoremstyle{plain}
\newtheorem{theorem}{Theorem}[section]

\newtheorem{proposition}[theorem]{Proposition}

\theoremstyle{definition}

\theoremstyle{remark}

\usepackage{array}
\usepackage{graphicx}
\usepackage{wrapfig}
\usepackage{multirow}
\usepackage{pifont}
\usepackage{enumitem}

\definecolor{orange}{HTML}{cc7700}
\definecolor{gray}{HTML}{efefef}
\definecolor{accgray}{RGB}{239,239,239}
\definecolor{citecolor}{HTML}{0071BC}
\definecolor{linkcolor}{HTML}{ED1C24}
\definecolor{kittiheader}{RGB}{229,225,245}
\definecolor{nuscenesheader}{RGB}{225,232,243}
\definecolor{kittitext}{RGB}{88,46,112}
\definecolor{nuscenestext}{RGB}{47,85,151}
\definecolor{ablationgreen}{RGB}{40,167,69}
\definecolor{ablationred}{RGB}{220,53,69}

\newlength\savewidth
\newcommand\shline{\noalign{\global\savewidth\arrayrulewidth
		\global\arrayrulewidth 1.pt}\hline\noalign{\global\arrayrulewidth\savewidth}}

\newcommand{\YesV}{\textcolor{ablationgreen}{\ding{51}}}
\newcommand{\NoX}{\textcolor{ablationred}{\ding{55}}}

\newcommand{\tablestyle}[2]{\setlength{\tabcolsep}{#1}\renewcommand{\arraystretch}{#2}\centering\footnotesize}

\newcommand\mypara[1]{\vspace{0mm}\noindent\textbf{#1}}

\let\originalleft\left
\let\originalright\right
\renewcommand{\left}{\mathopen{}\mathclose\bgroup\originalleft}
\renewcommand{\right}{\aftergroup\egroup\originalright}

\definecolor{mymodelcolor}{RGB}{237,125,49}
\newcommand{\mymodel}{\textcolor{mymodelcolor}{\ensuremath{\boldsymbol{\pi^2}}}\xspace}

\title{\mymodel: A Simple Framework for 2D-to-3D Registration}

\author{%
  \textbf{Hao Deng\textsuperscript{1} \quad Xiangtai Yang\textsuperscript{1} \quad Guangmingzi Yang\textsuperscript{2} \quad Xijing Wang\textsuperscript{1}} \\[2pt]
  \textbf{Yuanxiao Ma\textsuperscript{2} \quad Sisi Li\textsuperscript{1} \quad Zhiqiang Tian\textsuperscript{1} \quad Shaoyi Du\textsuperscript{1}\thanks{Corresponding author.}} \\[4pt]
  {\small\normalfont\textsuperscript{1}State Key Laboratory of Human-Machine Hybrid Augmented Intelligence,} \\
  {\small\normalfont Institute of Artificial Intelligence and Robotics, Xi'an Jiaotong University} \\[2pt]
  {\small\normalfont\textsuperscript{2}China Mobile Communications Group Co., Ltd.} \\[2pt]
  {\small\normalfont\texttt{denghao293@stu.xjtu.edu.cn} \quad \texttt{dushaoyi@xjtu.edu.cn}}
}

\begin{document}

\maketitle
\vspace{-22pt}

\begin{abstract}
	In this paper, we present \mymodel, a simple, efficient, and accurate image-to-point-cloud (I2P) registration framework. 
	Instead of relying on intermediate targets such as 2D--3D correspondences, matching confidence, visibility masks, overlap regions, or pose-related proxies, we reformulate I2P registration as point-wise camera-centered coordinate regression. 
	Given a target image and an unaligned LiDAR point cloud, \mymodel directly predicts where each sampled 3D point should lie in the target camera frame. 
	The predicted camera-centered point set is then aligned with the original point set through closed-form SVD-based rigid alignment, yielding the final relative pose without iterative pose optimization or a learned pose-regression head. 
	To improve robustness under large viewpoint changes and sparse outdoor observations, we further introduce a lightweight camera-ray-based regularization objective that provides visibility-aware supervision during training, without requiring an additional visibility or overlap detection network.
	Experiments on KITTI and nuScenes show that \mymodel outperforms the previous SoTA method ICL by 2.47 and 6.72 percentage points in registration success rate, respectively, while running in real time at about 25 FPS, corresponding to an up to 6$\times$ speedup over ICL.
	Project page: \url{https://github.com/DengH293/P2I}.
\end{abstract}

\section{Introduction}
\label{sec:intro}

I2P registration~\cite{feng20192d3d,li2012worldwide} is a fundamental problem for 3D perception, aiming to estimate the relative rigid transformation between a camera image and a 3D point cloud map of the same scene~\cite{moreno2007accurate}. 
It is particularly important in autonomous driving and mobile robotics, where accurate alignment between onboard camera observations and LiDAR maps is essential for visual localization~\cite{wang2025end,kim2023ep2p,cattaneo2025cmrnext}, navigation~\cite{Yang-RSS-23}, visual odometry~\cite{zheng2024fast}, and map-based 3D reconstruction~\cite{murai2025mast3r}. 
Despite its importance, outdoor I2P registration remains challenging due to the substantial modality gap between dense but depth-ambiguous images and sparse but metric LiDAR point clouds. 
In real-world driving scenes, this gap is further amplified by long-range sparsity, occlusion, repetitive urban structures, dynamic objects, illumination changes, and large viewpoint variations.

\begin{figure}[t]
	\vspace{0pt}
	\begin{center}
		\includegraphics[width=0.95\linewidth]{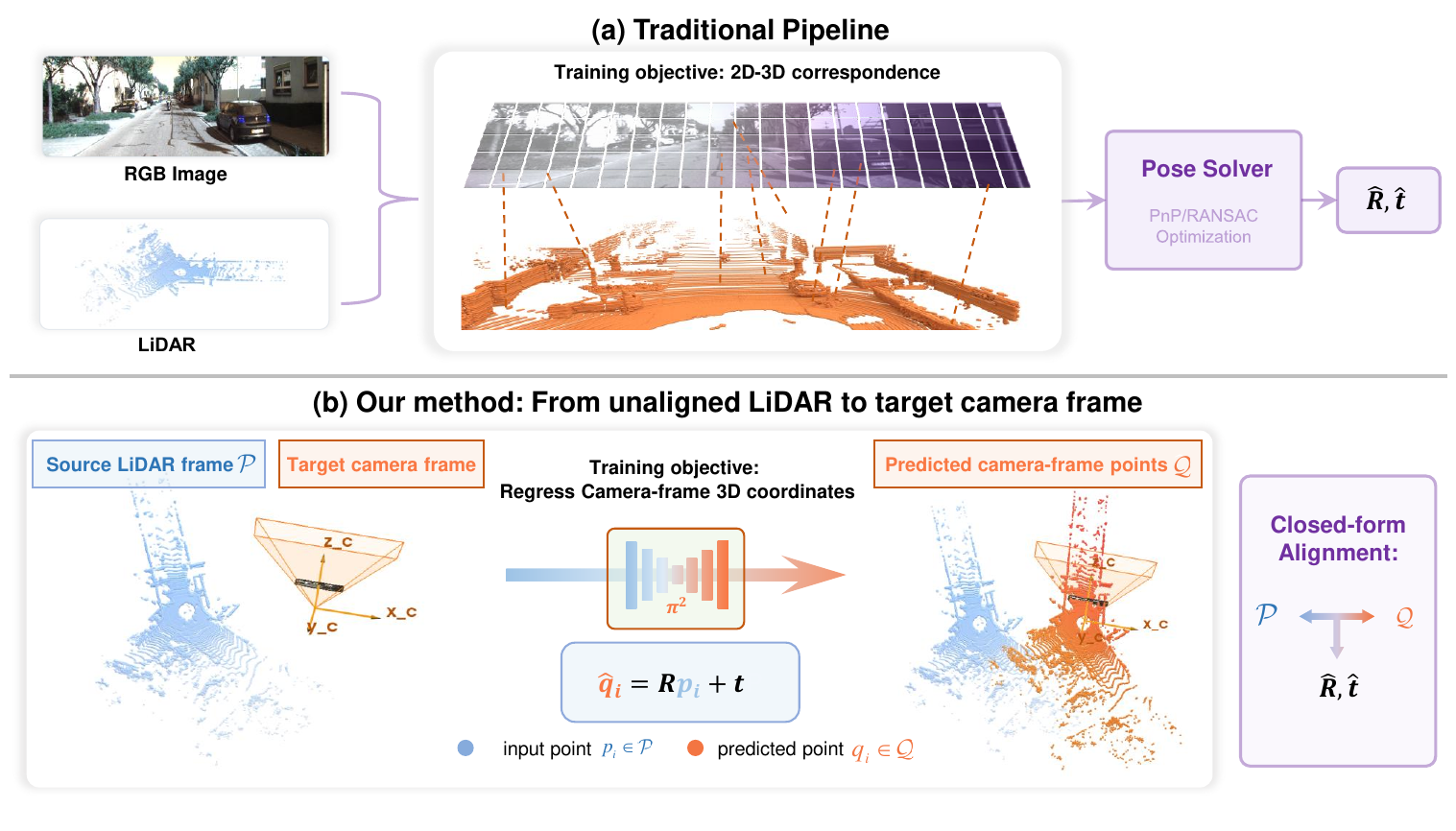}
	\end{center}
	\vspace{-12pt}
	\caption{
		\textbf{From correspondence-driven I2P registration to camera-centered geometric regression.}
		(a) Representative I2P pipelines learn intermediate cross-modal cues, such as 2D--3D correspondences, and then recover the pose with a downstream solver.
		(b) Our method instead predicts the target-camera-frame coordinates of sampled LiDAR points conditioned on the image observation.
		The final pose is recovered by closed-form SVD alignment between the original sampled points and the predicted camera-frame points.
		This avoids treating explicit 2D--3D correspondence estimation as the supervised output and pose-recovery bottleneck.
	}
	\label{fig:method_comparison}
	\vspace{-10pt}
\end{figure}

To bridge the modality gap between images and point clouds, existing learning-based I2P methods usually introduce cross-modal geometric cues before pose recovery. 
A representative line of work establishes 2D--3D associations between image pixels or patches and 3D points or local regions, and then estimates the camera pose using geometric solvers such as PnP, RANSAC, or differentiable variants~\cite{feng20192d3d,ren2022corri2p,kang2023cofii2p,li20232d3d}, as illustrated in the upper part of Fig.~\ref{fig:method_comparison}.
Other methods avoid explicit point-to-pixel matching by predicting auxiliary geometric cues, such as frustum membership, overlapping regions, rays, or other pose-related quantities~\cite{cattaneo2019cmrnet,li2021deepi2p}. 
Moreover, in outdoor map-based registration, the LiDAR map often covers a much larger spatial extent than the camera field of view. 
Therefore, many pipelines need to explicitly or implicitly identify the view-relevant subset of 3D geometry before reliable cross-modal fusion or pose recovery. 
Overall, existing methods typically construct a cross-modal geometric bridge first, and then infer the final pose from this bridge.

Despite their progress, the learning objectives of existing methods are still mainly defined on intermediate geometric representations, rather than directly on the final coordinate-frame alignment objective.
This leads to two limitations in outdoor I2P registration.
\textbf{First, from the efficiency perspective}, additional stages such as overlap or visibility prediction, candidate filtering, robust hypothesis verification, and iterative pose optimization may increase inference complexity.
\textbf{Second, from the accuracy perspective}, the final pose is highly sensitive to the reliability of the preceding geometric cues.
Ambiguous correspondences, inaccurate overlap estimation, or noisy pose proxies may propagate errors to subsequent cross-modal fusion, matching, or pose recovery.
As a result, registration accuracy largely depends on whether these intermediate targets can provide sufficiently reliable and fine-grained geometric evidence for pose estimation.
This raises a natural question: \textit{can I2P registration be solved without learning correspondences or visibility proxies, by directly predicting the camera-frame coordinates of 3D points?}

Motivated by this observation, we reformulate outdoor I2P registration as point-wise camera-centered coordinate regression, as illustrated in Fig.~\ref{fig:method_comparison}(b).
Rather than supervising cross-modal similarity, correspondences, visibility masks, or other pose-related proxies, we directly learn a pose-induced geometric target: the target-camera-frame coordinate of each sampled LiDAR point.
We do not aim to remove cross-modal interaction; instead, we use it internally to infer where each sampled 3D point should lie in the target camera frame, while avoiding explicit correspondences as the supervised output and pose-recovery bottleneck.

To instantiate this formulation, we propose \mymodel, a camera-centered geometric regression framework with a direct output-and-pose-recovery pipeline.
We denote our framework as \mymodel, a stylized form of P2I, since it maps sampled 3D points into the target camera-centered coordinate system conditioned on the image observation.
Its simplicity lies in predicting source-point-indexed camera-frame coordinates and recovering the pose through closed-form SVD, without separate correspondence, overlap/visibility, or learned pose-prediction branches.
Each sampled point retains its identity during cross-modal fusion and predicts its own target-camera-frame coordinate.
We further introduce a training-time camera-ray-based auxiliary loss that encourages valid predicted coordinates to align with their corresponding viewing rays.
This loss injects camera-view geometric constraints at the objective level, stabilizing coordinate regression while preserving this direct coordinate-to-pose pipeline.
Experiments on KITTI and nuScenes demonstrate that the proposed formulation is both accurate and efficient.
Our method achieves the highest registration success rates on both benchmarks, reaching 99.96\% on KITTI and 97.66\% on nuScenes, improving over the previous baseline ICL by 2.47 and 6.72 percentage points, respectively.
It also runs at 0.04s per image--point cloud pair, corresponding to real-time inference at about 25 FPS.
These results support direct camera-frame coordinate regression as an efficient alternative to correspondence-driven I2P registration.

In summary, our contributions are threefold:
\begin{itemize}[leftmargin=12pt,topsep=2pt,itemsep=2pt]
	\item We introduce a camera-centered geometric regression formulation for I2P registration, which directly predicts the target-camera-frame coordinates of sampled LiDAR points instead of treating 2D--3D correspondences or other intermediate geometric cues as the primary supervised output.
	
	\item We instantiate this formulation with a simple coordinate-to-pose pipeline that recovers the pose via closed-form SVD alignment, together with a training-time ray-consistency loss that imposes visibility-aware geometric constraints without additional visibility or overlap detection networks.

	\item Extensive experiments on KITTI and nuScenes demonstrate that our method achieves state-of-the-art registration success rates, runs in real time at about 25 FPS, and is up to 6$\times$ faster than recent baselines, while showing strong robustness to large initialization errors.
\end{itemize}

\section{Related Work}
\label{sec:related_work}

\mypara{Image-to-Point Cloud Registration.}
I2P registration estimates the relative pose between a camera image and a 3D point cloud.
The modality gap between dense but depth-ambiguous images and sparse metric point clouds makes this task challenging, particularly under large viewpoint changes and partial overlap.
Existing learning-based methods address this problem through different geometric representations.
CMRNet~\cite{cattaneo2019cmrnet} explores pose regression, while DeepI2P~\cite{li2021deepi2p} predicts frustum membership and recovers the pose through inverse camera projection.
Other approaches exploit virtual points~\cite{zhou2023differentiable}, implicit correspondence learning~\cite{li2025implicit}, and ray-based geometric reasoning~\cite{li2024rayi2p}.
Our work studies a coordinate-regression formulation that uses cross-modal interaction to predict target-camera-frame coordinates for sampled LiDAR points, followed by closed-form rigid alignment.

\mypara{Correspondence-Centric Registration.}
A major line of I2P research establishes 2D--3D correspondences and then estimates the pose using geometric solvers.
Representative methods improve cross-modal association through sparse pixel-point matching~\cite{feng20192d3d,wang2021p2}, dense correspondence learning~\cite{ren2022corri2p}, coarse-to-fine matching~\cite{kang2023cofii2p}, transformer-based interaction~\cite{li20232d3d}, and graph reasoning~\cite{bie2025graphi2p}.
The quality, inlier ratio, and spatial distribution of the estimated correspondences affect the reliability of downstream pose recovery.
In outdoor I2P registration, sparse observations, occlusion, repetitive structures, and limited overlap can make these associations ambiguous.
Visibility estimation, correspondence filtering, and robust hypothesis verification help address these difficulties, but can introduce additional prediction or processing stages.
These considerations motivate predicting a camera-frame coordinate for each sampled source point, with the source--prediction pairing preserved by point identity.
This removes the need to estimate an additional 2D--3D correspondence set for pose recovery, although pose accuracy depends on the geometric consistency of the predicted coordinates.

\mypara{Coordinate Regression for Geometric Vision.}
Predicting 3D coordinates is an established approach to geometric localization and reconstruction.
SCoRe forests~\cite{shotton2013scene} regress scene coordinates from RGB-D observations, associating image pixels with locations in a known scene coordinate frame for robust camera relocalization.
DSAC~\cite{brachmann2017dsac} incorporates differentiable RANSAC into a learned localization pipeline, enabling training with an objective defined on the final pose.
More recently, DUSt3R~\cite{wang2024dust3r} predicts image-indexed pointmaps in a shared coordinate frame and integrates predictions from multiple image pairs through global alignment.
Our method shares the principle of learning geometric quantities directly, while focusing on a source-point-anchored coordinate-to-pose interface for I2P registration.
Given a target image and an unaligned metric LiDAR point cloud, \mymodel predicts the target-camera-frame coordinate of each sampled source point.
Unlike image-indexed scene coordinates or pointmaps, these predictions retain their pairing with the observed source points by construction, directly supporting closed-form 3D--3D Kabsch/SVD alignment.
The contribution lies in this identity-preserving prediction and pose-recovery interface under sparse geometry and partial overlap, with a training-time camera-ray constraint providing complementary geometric supervision.

\section{Methods}
\label{sec:Methods}
\vspace{-4pt}
\subsection{Preliminary: Intermediate-Target-Driven I2P Registration}
\label{sec:preliminary}
\vspace{-4pt}
\mypara{Problem Formulation.}
Given an image $\mathcal{I}$ and a point cloud 
$\mathcal{P}=\{\mathbf{p}_i\}_{i=1}^{N}$ of the same scene, 
image-to-point-cloud registration aims to estimate the rigid transformation
$\mathcal{T}=(\mathbf{R},\mathbf{t})\in SE(3)$
that aligns the point-cloud coordinate frame to the target camera coordinate frame.
Under $\mathcal{T}$, each point $\mathbf{p}_i$ is transformed into its camera-centered coordinate:
\begin{equation}
	\mathbf{q}_i = \mathbf{R}\mathbf{p}_i+\mathbf{t}.
\end{equation}
The goal of I2P registration is to recover $\mathcal{T}$ from the cross-modal observations $(\mathcal{I},\mathcal{P})$.

\mypara{Intermediate-Target-Driven Formulation.}
Due to the modality gap between images and point clouds, existing learning-based I2P methods usually introduce intermediate targets before recovering the final pose.
This paradigm can be summarized as
\begin{equation}
	(\mathcal{I},\mathcal{P})
	\xrightarrow{\;g_\theta\;}
	\mathcal{M}_\theta
	\xrightarrow{\;\mathcal{A}\;}
	\widehat{\mathcal{T}},
	\label{eq:intermediate_paradigm}
\end{equation}
where $\mathcal{M}_\theta$ denotes the predicted intermediate target, including
2D--3D matches, matching confidence, or feature similarity~\cite{feng20192d3d,ren2022corri2p,kang2023cofii2p,li20232d3d},
overlap or frustum cues~\cite{li2021deepi2p,ren2022corri2p},
or pose-related proxies~\cite{cattaneo2019cmrnet};
and $\mathcal{A}$ denotes the subsequent pose recovery module, such as a geometric solver,
an optimization procedure, or a learned pose head.
In this view, existing methods first construct a cross-modal geometric bridge and then infer the final pose from it.

\mypara{Limitations of intermediate targets.}
Although intermediate targets provide useful cross-modal cues, they are not the final quantity required by I2P registration.

\begin{enumerate}[label=\arabic*),topsep=1pt,itemsep=2pt,leftmargin=20pt]
	\item \textbf{Indirect pose control.}\,
	Intermediate targets are optimized by surrogate losses, such as matching, confidence,
	visibility, or pose-proxy objectives. Their improvements do not necessarily reduce
	registration error, which also depends on the downstream solver or pose head.
	
	\item \textbf{Output-level coupling.}\,
	Many methods explicitly output correspondences, overlap regions, visibility masks,
	or other cross-modal proxies. However, I2P registration ultimately requires a rigid
	transformation, so cross-modal interaction can be used internally rather than exposed
	as the primary supervised output.
\end{enumerate}
These observations motivate a coordinate-level formulation that uses cross-modal interaction internally while directly predicting target-camera-frame coordinates for sampled 3D points, rather than supervising correspondences, visibility masks, overlap regions, or pose proxies.

\vspace{-4pt}
\subsection{I2P via Camera-Centered Geometric Regression}
\begin{figure}[!ht]
	\vspace{-16pt}
	\begin{center}
		\includegraphics[width=0.95\linewidth]{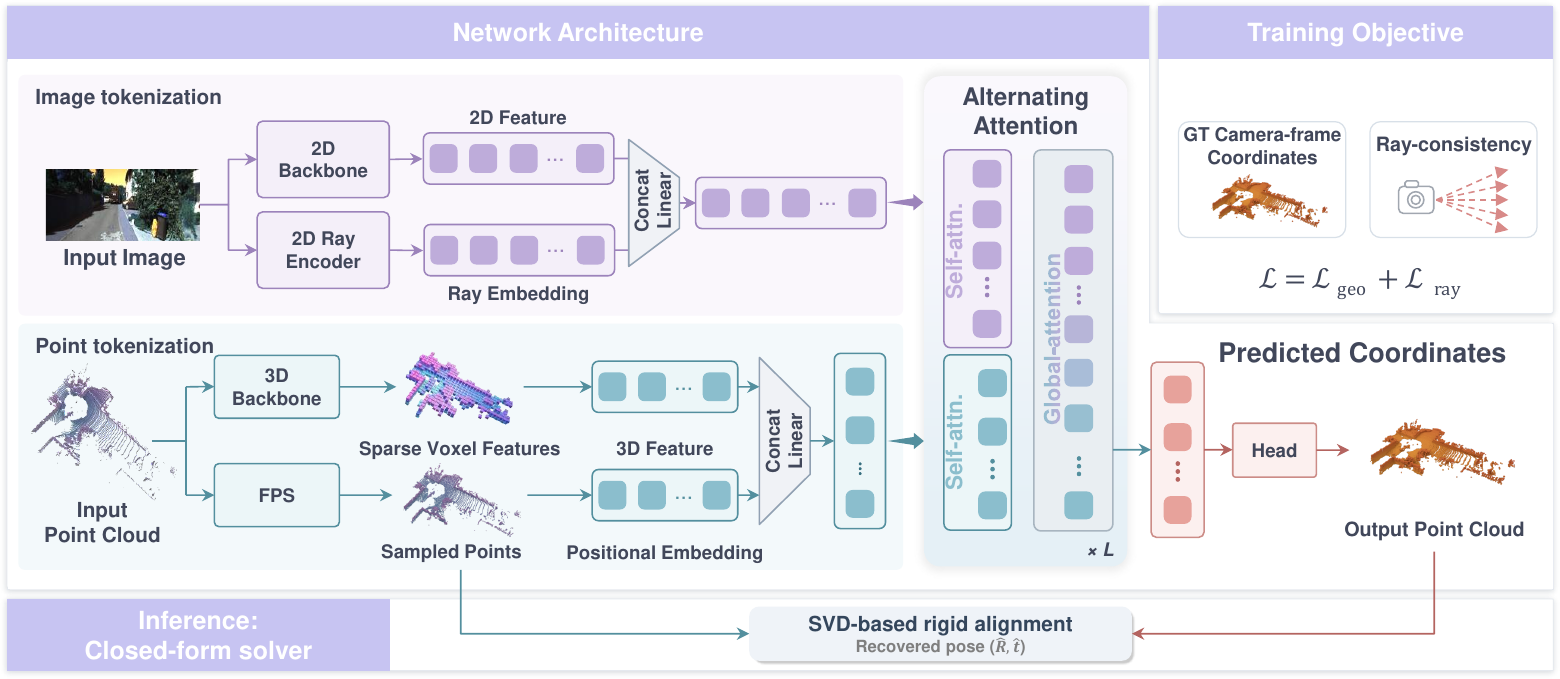}
	\end{center}
	\vspace{-2pt}
	\caption{\small
	\textbf{Overview of the proposed \mymodel framework}. The image and point-cloud branches produce geometry-aware tokens, which are fused by an alternating-attention Transformer. The fused point tokens regress camera-frame coordinates for sampled 3D points. During training, the model is supervised by coordinate regression and ray-consistency losses; during inference, the final pose is recovered by closed-form SVD-based rigid alignment.
	}
	\label{fig:pipeline}
	\vspace{-10pt}
\end{figure}

\vspace{-4pt}
\mypara{Reformulation and Pose Recovery.}
Building on the above observation, we formulate I2P registration as point-wise camera-centered coordinate regression, as illustrated in Fig.~\ref{fig:pipeline}.
Let $\mathcal{P}_s=\{\mathbf{p}_i\}_{i=1}^{M}$ denote the input point set sampled from $\mathcal{P}$ by farthest point sampling (FPS).
For each sampled point $\mathbf{p}_i$, its target is the camera-centered coordinate $\mathbf{q}_i$ defined in Eq.~(1).
Our network predicts this target as
\begin{equation}
	\widehat{\mathbf{q}}_i=f_\theta(\mathcal{I},\mathbf{p}_i,\mathcal{P}).
\end{equation}

Once the predicted camera-centered point set
$\widehat{\mathcal{Q}}_s=\{\widehat{\mathbf{q}}_i\}_{i=1}^{M}$
is obtained, the final pose is recovered by rigid alignment between the input points and their predicted camera-frame coordinates:
\begin{equation}
	(\widehat{\mathbf{R}},\widehat{\mathbf{t}})
	=
	\arg\min_{\mathbf{R}\in SO(3),\,\mathbf{t}}
	\sum_{i=1}^{M}
	\left\|
	\mathbf{R}\mathbf{p}_i+\mathbf{t}-\widehat{\mathbf{q}}_i
	\right\|_2^2.
	\label{eq:pose_recovery}
\end{equation}
This is a standard Procrustes problem and can be solved in closed form via singular value decomposition (SVD).
This formulation makes the network output directly compatible with 3D--3D rigid alignment, avoiding an additional correspondence construction or pose-regression head.

\mypara{2D/3D Tokenization.}
To support camera-centered geometric regression, we transform both the point cloud and the image into geometry-aware token representations.
For the point cloud, the token should preserve not only local 3D structure but also the metric identity of each sampled point.
For the image, the token should encode both visual appearance and camera-view geometry.
These modality-specific tokens provide a unified representation for subsequent cross-modal fusion.

\textit{(1) Point tokenization.}\,
We encode the voxelized point cloud using a sparse-convolution backbone, which is well suited to outdoor LiDAR data and efficiently aggregates local 3D context over sparse voxel neighborhoods.
Specifically, the sparse encoder produces voxel-level features and associates each output voxel with its nearest input point:
\begin{equation}
	\left\{
	(\widetilde{\mathbf{p}}_k,\widetilde{\mathbf{g}}_k^{P})
	\right\}_{k=1}^{N_v}
	=
	\mathcal{E}_{P}(\mathcal{P}),
\end{equation}
where $\widetilde{\mathbf{p}}_k$ is the representative input point of the $k$-th output voxel, and $\widetilde{\mathbf{g}}_k^{P}$ is the corresponding local 3D feature.
We then apply FPS on the representative points to obtain the sampled point set $\mathcal{P}_s=\{\mathbf{p}_i\}_{i=1}^{M}$.
Each sampled point $\mathbf{p}_i$ inherits the sparse feature of its selected representative point, denoted by $\mathbf{g}_i^{P}$.
To preserve both relative geometry and global metric identity, we further encode each sampled point using both its absolute coordinate and its coordinate relative to the centroid of the sampled set with a lightweight MLP $\psi_P(\cdot)$.
The final point token is constructed as
\begin{equation}
	\mathbf{z}_i^{P}
	=
	\phi_P
	\left(
	\left[
	\mathbf{g}_i^{P},
	\psi_P\!\left(
	\left[
	(\mathbf{p}_i-\bar{\mathbf{p}})^\top,
	\mathbf{p}_i^\top
	\right]^\top
	\right)
	\right]
	\right),
\end{equation}
where
$\bar{\mathbf{p}}=\frac{1}{M}\sum_{i=1}^{M}\mathbf{p}_i$
is the centroid of the point set.

\textit{(2) Image tokenization.}\,
For the image branch, we use a pretrained DINOv2
backbone~\cite{oquab2023dinov2} to extract token-aligned visual
features $\{\mathbf{f}_j^{I}\}_{j=1}^{N_I}$, where
$\mathbf{f}_j^{I}\in\mathbb{R}^{C}$ denotes the feature
associated with the $j$-th image token.
To encode camera-view layout, we associate each image token with its corresponding camera-ray direction.
Let $\mathbf{u}_j\in\mathbb{R}^{2}$ denote the image-plane coordinate of the token center, and let $\bar{\mathbf{u}}_j=[\mathbf{u}_j^\top,1]^\top$ be its homogeneous form.
The final image token is constructed as
\begin{equation}
	\begin{aligned}
		\mathbf{d}_j
		&=
		\frac{\mathbf{K}^{-1}\bar{\mathbf{u}}_j}
		{\|\mathbf{K}^{-1}\bar{\mathbf{u}}_j\|_2},
		\qquad
		\mathbf{z}_j^{I}
		=
		\phi_{I}
		\left(
		\left[
		\mathbf{f}_j^{I},
		\psi_{r}(\mathbf{d}_j)
		\right]
		\right),
	\end{aligned}
\end{equation}
where $\mathbf{K}$ is the camera intrinsic matrix, $\psi_{r}(\cdot)$ encodes the ray direction, and $\phi_{I}(\cdot)$ fuses the visual feature with the encoded ray cue.
When the token resolution is lower than the input image resolution, we compute ray directions on the image grid and resize the dense ray map to the token grid.

\mypara{Cross-Modal Geometry Fusion and Coordinate Regression.}
Given the point-token set $\mathcal{Z}^{P}=\{\mathbf{z}_i^{P}\}_{i=1}^{M}$ and the image-token set $\mathcal{Z}^{I}=\{\mathbf{z}_j^{I}\}_{j=1}^{N_I}$, we concatenate them into a unified multimodal sequence and process it with an alternating-attention Transformer:
\begin{equation}
	\widetilde{\mathcal{Z}}
	=
	\Phi_{\theta}
	\left(
	[\mathcal{Z}^{P},\mathcal{Z}^{I}]
	\right).
\end{equation}
Following the alternating-attention design, each block alternates between local and global attention
to propagate cross-modal context at different scopes.
The fused image tokens provide camera-view context for point-wise coordinate prediction, while the
prediction target remains attached to sampled 3D points rather than explicit 2D--3D matches.
Therefore, we retain only the fused point tokens
$\widetilde{\mathcal{Z}}^{P}=\{\widetilde{\mathbf{z}}_i^{P}\}_{i=1}^{M}$
and decode each of them with a lightweight regression head:
\begin{equation}
	\widehat{\mathbf{q}}_i
	=
	h_{\theta}(\widetilde{\mathbf{z}}_i^{P}).
\end{equation}
The resulting camera-centered point set
$\widehat{\mathcal{Q}}=\{\widehat{\mathbf{q}}_i\}_{i=1}^{M}$
is used to recover the final pose via Eq.~(\ref{eq:pose_recovery}).

\mypara{Loss Function.}
We supervise camera-centered coordinate regression using
coordinates normalized by a dataset-specific scale $s$.
The geometric loss averages the squared errors over the
$M$ sampled points and their three coordinate components:
\begin{equation}
	\mathcal{L}_{\mathrm{geo}}
	=
	\frac{1}{3M}
	\sum_{i=1}^{M}
	\left\|
	\frac{\widehat{\mathbf{q}}_i}{s}
	-
	\frac{\mathbf{q}_i}{s}
	\right\|_2^2.
\end{equation}
Here, $\mathbf{q}_i$ and $\widehat{\mathbf{q}}_i$ denote
ground-truth and predicted coordinates in physical units.
While $\mathcal{L}_{\mathrm{geo}}$ directly supervises a
pose-complete geometric target, coordinate regression remains
challenging in outdoor scenes with large viewpoint changes,
sparse observations, and many view-irrelevant 3D points.
Existing methods often address this issue by introducing additional visibility, overlap, or
frustum prediction branches to identify visually consistent geometry before pose recovery.
Instead, we use a training-only ray-consistency constraint to inject camera-view geometry
without adding any visibility prediction module at inference time.

Specifically, we associate sampled points with image rays by projecting their ground-truth
camera-frame coordinates onto the image plane and matching valid projections to the nearest
token-aligned camera rays within a distance threshold.
Let $\mathcal{V}$ denote the resulting set of valid point-ray pairs, and let
$\mathbf{r}_i \in \mathbb{R}^3$ be the camera ray associated with point $i$.
The auxiliary ray loss is defined as
\begin{equation}
	\mathcal{L}_{\mathrm{ray}}
	=
	\frac{1}{|\mathcal{V}|}
	\sum_{i\in\mathcal{V}}
	\left(
	1-
	\frac{
		\widehat{\mathbf{q}}_i^{\top}\mathbf{r}_i
	}{
		\|\widehat{\mathbf{q}}_i\|_2\,\|\mathbf{r}_i\|_2
	}
	\right).
\end{equation}
This term encourages the prediction to lie not only near the target 3D coordinate, but also along the correct viewing direction.
The final training objective is
\begin{equation}
	\mathcal{L}
	=
	\mathcal{L}_{\mathrm{geo}}
	+
	\lambda \mathcal{L}_{\mathrm{ray}}.
\end{equation}
Here, $\lambda$ controls the relative weight of the ray loss.
$\mathcal{L}_{\mathrm{geo}}$ supervises the full camera-frame
coordinates, while $\mathcal{L}_{\mathrm{ray}}$ provides
complementary viewing-direction supervision that is important
for robust coordinate learning.
The ray loss is a lightweight training-only camera-ray constraint:
it requires no additional prediction branch and introduces
no inference-time computation.

\subsection{Analysis: From Coordinate Regression to Pose Recovery}
\label{sec:analysis}

We provide a local stability analysis to show why camera-centered coordinate
regression is compatible with closed-form pose recovery. The purpose of this
analysis is not to prove global learnability of the network, but to clarify that
the supervised coordinate error directly perturbs the input of the SVD solver.
For each sampled point $\mathbf{p}_i\in\mathcal{P}_s$, let
$\mathbf{q}_i=\mathbf{R}\mathbf{p}_i+\mathbf{t}$ be its ground-truth
camera-frame coordinate, and let
$\mathbf{e}_i=\widehat{\mathbf{q}}_i-\mathbf{q}_i$ denote the prediction error.
We define the root-mean-square coordinate error as
\begin{equation}
	\delta
	=
	\left(
	\frac{1}{M}
	\sum_{i=1}^{M}
	\|\mathbf{e}_i\|_2^2
	\right)^{1/2}
	=
	\sqrt{3}\,s\sqrt{\mathcal{L}_{\mathrm{geo}}}.
\end{equation}

\begin{proposition}[Stability of coordinate-to-pose recovery]
	\label{prop:coord_pose_stability}
	Let $(\widehat{\mathbf{R}},\widehat{\mathbf{t}})$ be recovered by
	Eq.~(\ref{eq:pose_recovery}). If the sampled point set is non-degenerate,
	\begin{equation}
		\lambda_{\min}(\Sigma_P)\geq \gamma>0,
		\quad
		\Sigma_P
		=
		\frac{1}{M}
		\sum_{i=1}^{M}
		(\mathbf{p}_i-\bar{\mathbf{p}})
		(\mathbf{p}_i-\bar{\mathbf{p}})^\top,
	\end{equation}
	then, for sufficiently small coordinate perturbations,
	\begin{equation}
		\|\widehat{\mathbf{R}}-\mathbf{R}\|_F
		+
		\|\widehat{\mathbf{t}}-\mathbf{t}\|_2
		\leq
		C(\mathcal{P}_s)\delta,
	\end{equation}
	where $C(\mathcal{P}_s)$ depends on the scale and conditioning of the sampled
	point set.
\end{proposition}

For a fixed normalization scale $s>0$, Proposition~\ref{prop:coord_pose_stability} indicates that minimizing
$\mathcal{L}_{\mathrm{geo}}$ directly reduces the perturbation seen by the final
SVD-based pose recovery step. In contrast, intermediate-target losses, such as
correspondence scores, visibility masks, overlap labels, or pose proxies, affect
the final pose only through additional matching, selection, or optimization
stages. Thus, camera-frame coordinate regression provides a solver-compatible
supervision signal that is directly tied to the final rigid alignment problem.

\begin{table}[t]
	\centering
	\caption{\textbf{Quantitative results on NuScenes and KITTI.}
    $\mathrm{Acc.}$ denotes the success ratio under
$\mathrm{RRE}<5^\circ$ and $\mathrm{RTE}<2\,\mathrm{m}$.
Baseline results are quoted from ICL~\cite{li2025implicit}.}
	\label{tab:registration_results}
	\tablestyle{3pt}{1}
	\begin{tabular}{llcc>{\columncolor{accgray}}ccc>{\columncolor{accgray}}c}
		\shline
		\multirow{2}{*}{\textbf{Category}} & \multirow{2}{*}{\textbf{Method}} 
		& \multicolumn{3}{c}{\cellcolor{nuscenesheader}\textcolor{nuscenestext}{\textit{\textbf{NuScenes}}}}
		& \multicolumn{3}{c}{\cellcolor{kittiheader}\textcolor{kittitext}{\textit{\textbf{KITTI}}}} \\
		& & \cellcolor{nuscenesheader}RTE(m)$\downarrow$
		& \cellcolor{nuscenesheader}RRE($^\circ$)$\downarrow$
		& \cellcolor{nuscenesheader}Acc(\%)$\uparrow$
		& \cellcolor{kittiheader}RTE(m)$\downarrow$
		& \cellcolor{kittiheader}RRE($^\circ$)$\downarrow$
		& \cellcolor{kittiheader}Acc(\%)$\uparrow$ \\
		\hline
		\multirow{5}{*}{Matching-based}
		& CorrI2P~\cite{ren2022corri2p}
		& 3.04$\pm$60.76 & 3.73$\pm$9.03 & 49.00
		& 3.78$\pm$65.16 & 5.89$\pm$20.34 & 72.42 \\
		& VP2P-match~\cite{zhou2023differentiable}
		& 0.89$\pm$1.44 & 2.15$\pm$7.03 & 88.33
		& 0.75$\pm$1.13 & 3.29$\pm$7.99 & 83.04 \\
		& FreeReg~\cite{wang2023freereg}
		& - & - & -
		& 0.95$\pm$1.05 & 2.06$\pm$3.21 & 91.68 \\
		& CoFiI2P~\cite{kang2023cofii2p} 
		& 1.21$\pm$9.55 & 2.54$\pm$8.93 & -
		& 0.31$\pm$0.20 & 1.24$\pm$0.84 & - \\
		& ICL~\cite{li2025implicit}
		& \textbf{0.63$\pm$0.44} & 2.13$\pm$3.75 & 90.94
		& \textbf{0.20$\pm$0.21} & 1.24$\pm$2.34 & 97.49 \\
		\hline
		\multirow{4}{*}{Matching-free}
		& Grid Cls. + PnP \cite{li2021deepi2p}
		& 3.02$\pm$2.40 & 12.66$\pm$21.01 & 2.45
		& 3.64$\pm$3.46 & 19.19$\pm$28.96 & 11.22 \\
		& DeepI2P(3D)~\cite{li2021deepi2p}
		& 2.88$\pm$2.12 & 20.65$\pm$12.24 & 2.26
		& 4.06$\pm$3.54 & 24.73$\pm$31.69 & 3.77 \\
		& DeepI2P(2D)~\cite{li2021deepi2p}
		& 2.78$\pm$1.99 & 4.80$\pm$6.21 & 38.10
		& 3.59$\pm$3.21 & 11.66$\pm$18.16 & 25.95 \\
		& Ours 
		& 0.95$\pm$0.49 & \textbf{1.49$\pm$1.40} & \textbf{97.66}
		& 0.38$\pm$0.19 & \textbf{0.95$\pm$0.64} & \textbf{99.96} \\
		\shline
	\end{tabular}
\end{table}

\section{Experiments}
\label{sec:experiment}

\subsection{Datasets}
\paragraph{Evaluation Datasets.}
We follow previous works~\cite{bie2025graphi2p, zhou2023differentiable, ren2022corri2p} to conduct
experiments on two widely adopted benchmarks, namely KITTI and NuScenes. In both datasets, 2D images and 3D point clouds are synchronously captured by cameras and LiDAR sensors.

\mypara{KITTI Odometry~\cite{geiger2013vision}.}
Following the common protocol in previous work~\cite{li2021deepi2p}, sequences 00--08 are used for training, while sequences 09 and 10 are reserved for testing.
To simulate calibration errors, we apply random perturbations consisting of translations within $\pm 10$ m on the ground plane and arbitrary yaw rotations.
The input image resolution is resized to $168\times518$, whose height and width are both multiples of 14 to be compatible with the DINO patch size.

\mypara{nuScenes~\cite{caesar2020nuscenes}.}
For the NuScenes dataset, image--point cloud pairs are generated using the official SDK, where the point cloud is aggregated from neighboring LiDAR frames and the image is taken from the current frame.
We follow the official split of NuScenes and use 850 scenes for training and 150 scenes for testing.
The perturbation strategy is consistent with that used on KITTI.
Specifically, the input image resolution is resized to $168\times322$, whose height and width are both multiples of 14 to be compatible with the DINO patch size.

\subsection{Registration Performance}

\mypara{Quantitative comparison.}
Table~\ref{tab:registration_results} summarizes the quantitative comparison on NuScenes and KITTI.
Our method achieves the highest registration accuracy on both benchmarks, reaching 97.66\% on NuScenes and 99.96\% on KITTI.
It also obtains the best rotation accuracy on both datasets, with RREs of 1.49$^\circ$ and 0.95$^\circ$, respectively, while maintaining competitive translation errors.
Compared with representative matching-free baselines, such as Grid Cls.+PnP and DeepI2P, our approach delivers substantial improvements across all metrics, demonstrating the advantage of directly regressing camera-centered coordinates rather than relying on proxy-based pose cues.
Compared with recent matching-based methods, our method shows stronger final registration reliability, as indicated by its consistently higher accuracy on both benchmarks.
Notably, compared with the strongest previous baseline ICL, our method is conceptually simpler, requiring neither an explicit overlapping-region detection module nor a learned pose-regression head.
Despite this simpler formulation, it improves the registration accuracy by \textcolor{orange}{\textbf{\textit{2.47}}} percentage points on KITTI and \textcolor{orange}{\textbf{\textit{6.72}}} percentage points on NuScenes, while achieving real-time inference.

\begin{figure}[t]
	\vspace{-10pt}
	\begin{center}
		\includegraphics[width=0.99\linewidth]{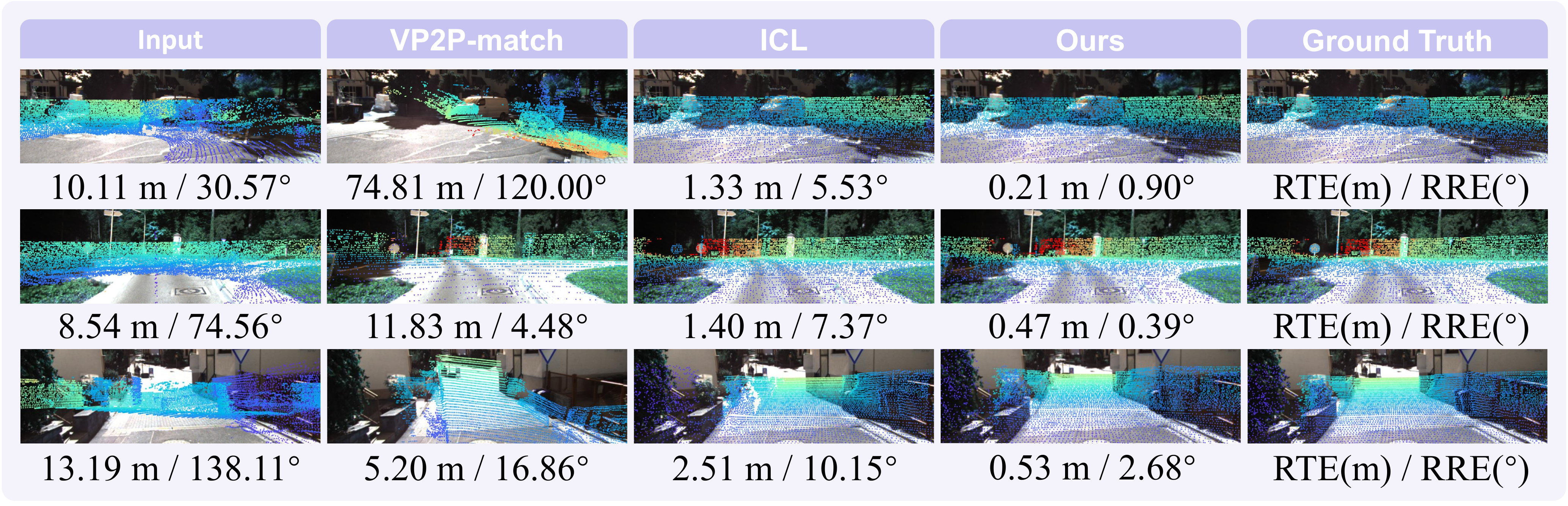}
	\end{center}
	\vspace{-7pt}
	\caption{
		Qualitative comparison of I2P registration results on KITTI dataset.
	}
	\label{fig:qualitative_kitti}
	\vspace{-10pt}
\end{figure}

\mypara{Qualitative comparison.}
Figure~\ref{fig:qualitative_kitti} presents qualitative comparisons on three KITTI examples under large initial misalignment. Starting from substantially perturbed inputs, our method consistently produces point-cloud projections that are visually closest to the ground-truth alignment, with clearer consistency along road layout, scene boundaries, and foreground structures. In contrast, VP2P-match often exhibits severe geometric drift or incorrect global alignment, while ICL achieves better recovery but still shows noticeable residual misalignment in challenging cases. Our method yields the lowest final errors in all three examples. These results further show that direct camera-centered coordinate regression leads to more reliable final registration than both correspondence-based and implicit relation modeling baselines.

\begin{wraptable}{r}{0.49\textwidth}
	\centering
	\vspace{-6pt}
	\caption{\textbf{Efficiency comparison.}}
	\label{tab:efficiency}
	\vspace{2pt}
	\tablestyle{2pt}{1.05}
	\begin{tabular}{lcc}
	\shline
	\textbf{Method}
	& \cellcolor{kittiheader}\textcolor{kittitext}{\rule[-3pt]{0pt}{12pt}\textbf{Model size (MB)}}
	& \cellcolor{kittiheader}\textcolor{kittitext}{\rule[-3pt]{0pt}{12pt}\textbf{Inference Time (s)}} \\
	\hline
	DeepI2P(3D)~\cite{li2021deepi2p} & 100.12 & 35.61 \\
	\rowcolor{gray}
	CorrI2P~\cite{ren2022corri2p} & 141.07 & 8.96 \\
	VP2P-match~\cite{zhou2023differentiable} & \textbf{30.73} & 0.19 \\
	\rowcolor{gray}
	CoFiI2P~\cite{kang2023cofii2p} & 39.09 & 0.18 \\
	ICL~\cite{li2025implicit} & 45.21 & 0.24 \\
	\rowcolor{gray}
	Ours & 276.36 & \textbf{0.04} \\
	\bottomrule
\end{tabular}

\end{wraptable}

\mypara{Efficiency comparison.}
Table~\ref{tab:efficiency} compares model size and inference time.
For baselines with available implementations, runtime is
remeasured on the same RTX 3090 GPU used for \mymodel.
The timing includes model inference and pose recovery,
excluding data loading.
For \mymodel, this covers feature extraction, multimodal fusion,
coordinate regression, and SVD-based pose recovery.
Our method achieves the fastest runtime of $\mathbf{0.04}$s per image--point cloud pair, corresponding to about 25 FPS.
It is about $4.75\times$ faster than VP2P-match, $4.5\times$ faster than CoFiI2P, and $6\times$ faster than ICL.
This efficiency benefits from our camera-centered coordinate regression formulation, which reduces pose recovery to closed-form rigid alignment without explicit correspondence construction, hypothesis verification, iterative refinement, or a learned pose-regression head.

\begin{wrapfigure}[16]{r}{0.49\textwidth}
	\centering
	\vspace{-8pt}
	\includegraphics[width=0.95\linewidth]{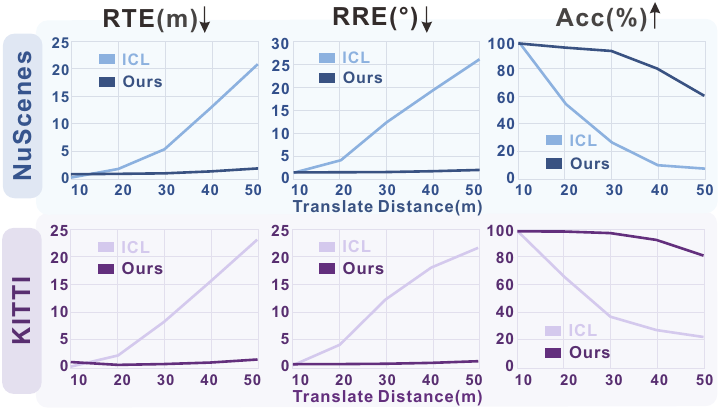}
	\vspace{2pt}
	\caption{\small
		\textbf{Robustness to large translation perturbations.}
		Models are trained under the standard $\pm 10$m translation perturbation and tested with progressively enlarged translation ranges up to 50m.
	}
	\label{fig:translation_robustness}
	\vspace{-8pt}
\end{wrapfigure}

\mypara{Robustness to large translation perturbations.}
In outdoor I2P registration, the standard evaluation protocol simulates initial calibration errors using translations within $\pm 10$m on the ground plane, together with arbitrary yaw rotations around the vertical axis.
However, practical outdoor registration may involve larger initial offsets than this standard setting.
As shown in Fig.~\ref{fig:translation_robustness}, ICL~\cite{li2025implicit} suffers from increasing RTE/RRE and a clear drop in Acc as the translation range grows, indicating its sensitivity to large initial misalignment.
In contrast, our method maintains lower pose errors and higher registration accuracy on both datasets, demonstrating stronger robustness to large-range initialization.

\subsection{Ablation Study}
\begin{figure}[t]
	\centering
	\vspace{0pt}
	
	\captionof{table}{\small \textbf{Ablation on geometry representations.} RelPos.: relative point position encoding $(\mathbf{p}_i-\bar{\mathbf{p}})$; AbsPos.: absolute point position encoding $\mathbf{p}_i$; RayEmb.: image ray embedding $\psi_r(\mathbf{d}_j)$. \YesV: included, \NoX: excluded.}
	\label{tab:ablation_ray_guided_pose_regression}
	\tablestyle{6.3pt}{1}
	\footnotesize
	\begin{tabular}{ccccc>{\columncolor{accgray}}ccc>{\columncolor{accgray}}c}
		\shline
		\multirow{2}{*}{\textbf{RelPos.}} & \multirow{2}{*}{\textbf{AbsPos.}} & \multirow{2}{*}{\textbf{RayEmb.}}
		& \multicolumn{3}{c}{\cellcolor{nuscenesheader}\textcolor{nuscenestext}{\textit{\textbf{NuScenes}}}}
		& \multicolumn{3}{c}{\cellcolor{kittiheader}\textcolor{kittitext}{\textit{\textbf{KITTI}}}} \\
		& &
		& \cellcolor{nuscenesheader}RTE(m)$\downarrow$
		& \cellcolor{nuscenesheader}RRE($^\circ$)$\downarrow$
		& \cellcolor{nuscenesheader}Acc(\%)$\uparrow$
		& \cellcolor{kittiheader}RTE(m)$\downarrow$
		& \cellcolor{kittiheader}RRE($^\circ$)$\downarrow$
		& \cellcolor{kittiheader}Acc(\%)$\uparrow$ \\
		\hline
		
		\YesV & \NoX & \NoX
		& 1.04$\pm$0.52 & 1.57$\pm$1.43 & 93.76
		& 0.62$\pm$0.54 & 1.77$\pm$5.02 & 96.85 \\
		
		\NoX & \YesV & \NoX
		& 1.01$\pm$0.55 & 1.54$\pm$1.49 & 94.55
		& 0.58$\pm$0.36 & 1.68$\pm$6.61 & 97.44 \\
		
		\YesV & \YesV & \NoX
		& \textbf{0.95$\pm$0.48} & 1.66$\pm$1.58 & 95.66
		& 0.41$\pm$0.28 & 1.28$\pm$0.93 & 98.78 \\
		
		\YesV & \YesV & \YesV
		& 0.95$\pm$0.49 & \textbf{1.49$\pm$1.40} & \textbf{97.66}
		& \textbf{0.38$\pm$0.19} & \textbf{0.95$\pm$0.64} & \textbf{99.96} \\
		
		\shline
	\end{tabular}
	
	\vspace{6pt}
	
	\begin{minipage}[t]{0.5\textwidth}
		\centering
		\vspace{0pt}
		
		\captionof{table}{\small \textbf{Ablation on point and image resolutions.}}
		\label{tab:resolution_sensitivity}
		\tablestyle{7pt}{1.15}
		\footnotesize
		\begin{tabular}{l|c|cc}
			\shline
			\textbf{\rule[-4pt]{0pt}{15pt}Setting}
			& \cellcolor{kittiheader}\textcolor{kittitext}{\rule[-4pt]{0pt}{15pt}\textbf{Configuration}}
			& \cellcolor{kittiheader}\textcolor{kittitext}{\rule[-4pt]{0pt}{15pt}\textbf{Acc.(\%)}$\uparrow$}
			& \cellcolor{kittiheader}\textcolor{kittitext}{\rule[-4pt]{0pt}{15pt}\textbf{Time(ms)}$\downarrow$} \\
			\hline
			\multirow{4}{*}{Point}
			& $M=500$  & 97.65 & 31 \\
			& $M=1000$ & 98.94 & 36 \\
			& $M=1500$ & 99.96 & 42 \\
			& $M=2000$ & 99.96 & 49 \\
			\hline
			\multirow{3}{*}{Image}
			& $126\times392$ & 98.66 & 38 \\
			& $168\times518$ & 99.96 & 42 \\
			& $210\times644$ & 99.96 & 55 \\
			\shline
		\end{tabular}

		\vspace{4pt}
		
		\captionof{table}{\small \textbf{Ablation on the pose recovery strategy.}}
		\label{tab:ablation_pose_recovery}
		\tablestyle{3pt}{1.}
		\begin{tabular}{lcc}
			\shline
			\textbf{Variant}
			& \cellcolor{nuscenesheader}\textcolor{nuscenestext}{\rule[-3pt]{0pt}{12pt}\textbf{\textit{NuScenes} Acc.}(\%)$\uparrow$}
			& \cellcolor{kittiheader}\textcolor{kittitext}{\rule[-3pt]{0pt}{12pt}\textbf{\textit{KITTI} Acc.}(\%)$\uparrow$} \\
			\hline
			w/o $\mathcal{L}_{\mathrm{ray}}$ & 75.16 & 85.78 \\
			\rowcolor{gray}
			Learned pose head & 89.85 & 94.11 \\
			RANSAC-SVD & 97.48 & 99.79 \\
			\rowcolor{gray}
			Full model & 97.66 & 99.96 \\
			\bottomrule
		\end{tabular}
	\end{minipage}
	\hfill
	\begin{minipage}[t]{0.45\textwidth}
		\centering
		\vspace{4pt}
		\includegraphics[width=0.94\linewidth]{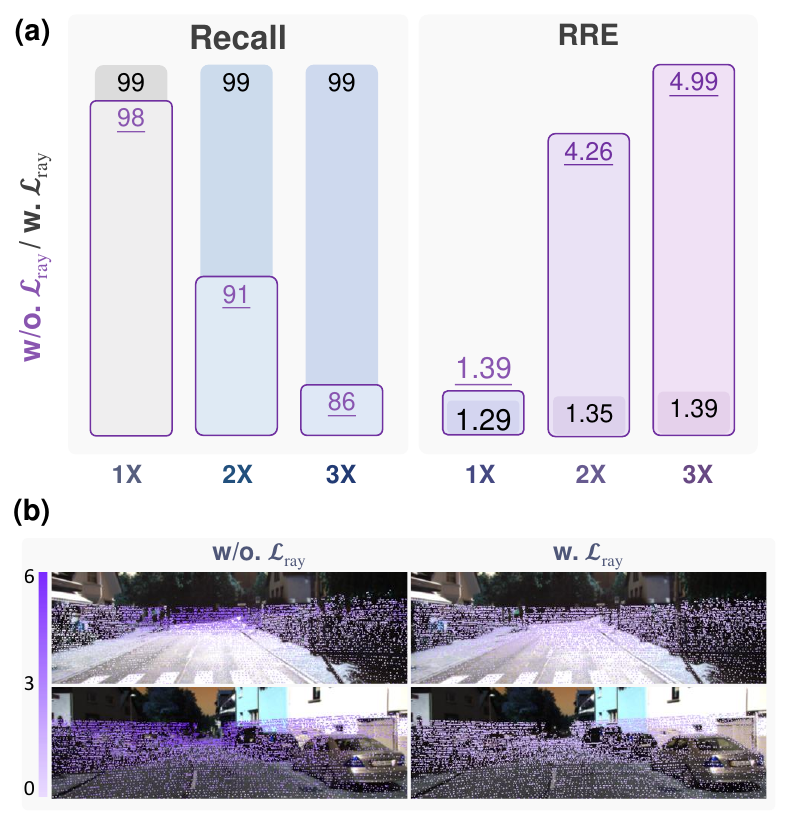}
		\vspace{-6pt}
		\captionof{figure}{
			\small \textbf{Ablation on Ray-Consistency Loss.}
		}
		\label{fig:ablation_ray_loss}
	\end{minipage}
	\vspace{-18pt}
\end{figure}

\mypara{Ablation on geometry-aware representations.}
Table~\ref{tab:ablation_ray_guided_pose_regression} ablates relative point coordinates, absolute point coordinates, and ray-aware image embeddings.
Using either relative or absolute coordinates already gives strong performance, and combining them further improves the results, showing that local geometry and global metric identity are complementary.
Adding ray-aware image embeddings achieves the best performance on both NuScenes and KITTI, confirming the importance of camera-view geometry for camera-centered coordinate regression.

\mypara{Ablation on sampled points and image resolution.}
Table~\ref{tab:resolution_sensitivity} studies the trade-off between accuracy and runtime under different numbers of FPS-sampled points and image resolutions on KITTI.
Increasing the number of sampled points improves accuracy up to $M=1500$, while using $M=2000$ brings negligible gains with higher computational cost.
Similarly, increasing the image resolution improves accuracy, but the gain becomes marginal beyond $168\times518$.
Based on this trade-off, we use $M=1500$ and adopt a DINO-compatible image resolution of $168\times518$ for KITTI by default.

\mypara{Ablation on Ray-Consistency Loss.}
Enlarging the input point-cloud scope introduces more out-of-view points and weakly related geometric structures, making effective geometry selection and cross-modal alignment more challenging.
Instead of relying on additional visibility prediction or overlap-region estimation modules, we inject camera-view geometric constraints at the training-objective level through the $\mathcal{L}_{\mathrm{ray}}$.
Although $\mathcal{L}_{\mathrm{geo}}$ already supervises full 3D coordinates, $\mathcal{L}_{\mathrm{ray}}$ provides a complementary normalized direction constraint along camera rays, making the regression less sensitive to depth-scale variation and irrelevant out-of-view geometry.
Fig.~\ref{fig:ablation_ray_loss} analyzes this design from both quantitative and qualitative perspectives.
In Fig.~\ref{fig:ablation_ray_loss}~(a), we enlarge the input point-cloud scope from $1\times$ to $3\times$.
Without $\mathcal{L}_{\mathrm{ray}}$, recall decreases and RRE increases as the scope grows, indicating reduced robustness to irrelevant 3D geometry.
In contrast, the full model maintains more stable recall and rotation accuracy across different scopes.
Fig.~\ref{fig:ablation_ray_loss}~(b) further shows that removing $\mathcal{L}_{\mathrm{ray}}$ leads to larger projection misalignment around road boundaries and scene structures.
These results demonstrate that $\mathcal{L}_{\mathrm{ray}}$ improves camera-view geometric consistency and enhances robustness to large-scope point clouds without an explicit visibility or overlap prediction branch.

\vspace{-4pt}
\mypara{Ablation on objective and pose recovery strategy.}
Table~\ref{tab:ablation_pose_recovery} compares Ray-Consistency Loss and different pose recovery strategies.
Removing Ray-Consistency Loss significantly degrades accuracy on both KITTI and NuScenes, indicating that it provides useful camera-view constraints for coordinate regression.
Replacing closed-form SVD with a learned pose head also hurts performance, suggesting that point-wise camera-frame coordinates are better exploited by explicit rigid alignment than by global pose regression.
RANSAC-SVD performs competitively but is slightly worse than direct SVD, likely because random sampling and thresholding may discard useful point-wise constraints and introduce hyperparameter sensitivity.
These results support our final design: Ray-Consistency Loss for coordinate regression and deterministic SVD for pose recovery.

\suppressfloats[t]
\begin{table}[t]
\centering
\begin{minipage}[t]{0.30\linewidth}
\vspace{0pt}
\caption{\small\textbf{Image dependence.}}
\label{tab:image_dependence}
\end{minipage}\hfill
\begin{minipage}[t]{0.68\linewidth}
\vspace{0pt}
\caption{\small\textbf{Indoor registration on 7-Scenes.} Recall (\%).}
\label{tab:indoor_registration}
\end{minipage}
\par\vspace{4pt}
\begin{minipage}[t]{0.30\linewidth}
\vspace{0pt}
\centering
\tablestyle{2pt}{1.15}
\begin{tabular*}{\linewidth}{@{\extracolsep{\fill}}lr@{}}
\shline
Image input & Acc. (\%) $\uparrow$ \\
\hline
Correctly paired & 99.96 \\
Intra-seq. shuffle & 74.61 \\
Cross-seq. shuffle & 67.48 \\
\shline
\end{tabular*}
\end{minipage}\hfill
\begin{minipage}[t]{0.68\linewidth}
\vspace{0pt}
\centering
\tablestyle{2pt}{1.533333}
\begin{tabular*}{\linewidth}{@{\extracolsep{\fill}}lrrrrrrrr@{}}
\shline
Method & Chess & Fire & Heads & Office & Pumpkin & Kitchen & Stairs & Mean \\
\hline
2D3D-MATR & \textbf{96.9} & 90.7 & 52.1 & \textbf{95.5} & 80.9 & 86.1 & 28.4 & 75.8 \\
\mymodel & 83.3 & \textbf{95.5} & \textbf{80.4} & 91.7 & \textbf{93.2} & \textbf{93.5} & \textbf{39.1} & \textbf{82.4} \\
\shline
\end{tabular*}
\end{minipage}
\end{table}

\subsection{Generalization and Robustness}
\label{sec:extended_evaluation}

\mypara{Full 6-DoF perturbations.}
We retrain and evaluate \mymodel on KITTI with three-axis
translations and unrestricted roll, pitch, and yaw.
Under the same success criterion
($\mathrm{RTE}<2\,\mathrm{m}$ and $\mathrm{RRE}<5^\circ$),
the model achieves 98.44\% accuracy, compared with 99.96\%
under the standard horizontal-translation-and-yaw setting.
The decrease of 1.52 percentage points indicates that
\mymodel maintains strong registration performance
under full 6-DoF perturbations.

\mypara{Dependence on the target image.}
We keep the trained model fixed and replace its KITTI test images with images from either the same sequence, at approximately $50$m separation, or the other test sequence (09 versus 10).
Table~\ref{tab:image_dependence} shows substantial accuracy drops in both cases.
Thus, although outdoor geometry provides useful priors, correctly paired images materially contribute to registration.

\mypara{Few-shot cross-dataset adaptation.}
Starting from KITTI pretraining, we fine-tune on 5\% of the nuScenes training pairs (3,146 pairs) for two epochs and evaluate on all 13,158 evaluation pairs.
The model achieves 56.77\% accuracy, with RTE $1.72\pm1.33$m and RRE $4.59\pm10.36^\circ$.
This experiment demonstrates partial transfer with limited target-domain supervision, while the remaining gap to dataset-specific training indicates a substantial domain shift.

\mypara{Indoor registration.}
We evaluate on 7-Scenes using the split and Registration Recall protocol of 2D3D-MATR~\cite{li20232d3d}, with success defined by alignment RMSE below 10$\,$cm.
As shown in Table~\ref{tab:indoor_registration}, \mymodel achieves 82.4\% mean recall, exceeding the reported 2D3D-MATR result by 6.6 percentage points and improving on five of seven scenes.
These results extend the evaluation to indoor geometry, while the lower recall on Stairs indicates remaining challenges.

\vspace{-6pt}
\section{Conclusion}
\label{sec:conclusion}

\vspace{-6pt}

We presented \mymodel, a simple and effective matching-free framework for image-to-point cloud registration.
Instead of relying on explicit 2D--3D correspondences, overlap prediction, or learned pose heads, our method directly regresses camera-centered coordinates for sampled 3D points and recovers the final pose through closed-form rigid alignment.
With geometry-aware point and image representations and an auxiliary ray-consistency loss, the proposed framework achieves strong accuracy, robustness, and efficiency on both KITTI and nuScenes.
These results highlight a formulation-level insight: rigid cross-modal registration can be effectively solved without explicit correspondence reasoning when the learning objective is defined on pose-complete geometric quantities.
We hope this formulation can provide a useful basis for future research on scalable cross-modal registration.

\section*{Acknowledgments}
This work was supported by New Generation Artificial Intelligence-National Science and Technology Major Project under Grant No. 2025ZD0124204, the National Natural Science Foundation of China under Grant Nos. U24A20252, 62327808, the Postdoctoral Research Funding Project of Shaanxi Province under Grant No. 2025BSHSDZZ023, the Fundamental Research Funds for the Central Universities under Grant No. xtr062025010 and xzy012026035, the Xi'an Jiaotong University-China Mobile Communications Group Co., Ltd.  Joint Institute.
{
	\small
	\bibliographystyle{plain}
	\bibliography{main}
}

\end{document}